%% file: sigconf.tex
\documentclass[sigconf]{acmart}

\usepackage{multirow}
\usepackage{dblfloatfix}
\usepackage{graphicx}
\usepackage{booktabs}
\usepackage{lipsum}
\usepackage{xcolor}
\usepackage{tabularx}
\usepackage{subcaption}
\usepackage[capitalise]{cleveref}

\usepackage{array}

\AtBeginDocument{%
  }

\copyrightyear{2027}
\acmYear{2027}
\setcopyright{cc}
\setcctype{by}
\acmConference[WSDM '27]{Proceedings of the Twentieth ACM International Conference on Web Search and Data Mining}{February 15--19, 2027}{Hong Kong, China}
\acmBooktitle{Proceedings of the Twentieth ACM International Conference on Web Search and Data Mining (WSDM '27), February 15--19, 2027, Hong Kong, China}
\acmDOI{10.1145/3862322.3863701}
\acmISBN{979-8-4007-3117-4/2027/02}

\begin{document}

\title{Automated Knowledge Graph Construction for Job Recommendation}

\author{Roan Schellingerhout} \orcid{0000-0002-7388-309X}
\affiliation{%
\institution{Maastricht University}
\streetaddress{Paul-henri Spaaklaan 1}
\city{Maastricht}
\state{Limburg}
\country{The Netherlands}
\postcode{6229 EN}
}
\email{roan.schellingerhout@maastrichtuniversity.nl}

\author{Mesut Kaya}
\orcid{0000-0003-2305-6683}
\email{meska@itu.dk}
\affiliation{%
\institution{IT University of Copenhagen}
\city{Copenhagen}
\country{Denmark}
}

\author{Toine Bogers} \orcid{0000-0003-0716-676X}
\affiliation{%
\institution{IT University of Copenhagen}
\streetaddress{Rued Langgaards Vej 7}
\city{Copenhagen}
\state{Byen København}
\country{Denmark}
\postcode{2300 København S}
}
\email{tobo@itu.dk}

\author{Francesco Barile} \orcid{0000-0003-4083-8222}
\affiliation{%
\institution{Maastricht University}
\streetaddress{Paul-henri Spaaklaan 1}
\city{Maastricht}
\state{Limburg}
\country{The Netherlands}
\postcode{6229 EN}
}
\email{f.barile@maastrichtuniversity.nl}

\author{Nava Tintarev} \orcid{0000-0002-5007-5161}
\affiliation{%
\institution{Maastricht University}
\streetaddress{Paul-henri Spaaklaan 1}
\city{Maastricht}
\state{Limburg}
\country{The Netherlands}
\postcode{6229 EN}
}
\email{n.tintarev@maastrichtuniversity.nl}

\renewcommand{\shortauthors}{Roan Schellingerhout, Mesut Kaya, Toine Bogers, Francesco Barile, \& Nava Tintarev}
\begin{abstract}
    Graph neural networks (GNNs) have become increasingly popular for job recommendation in recent years, due to their strong ranking performance and ability to incorporate structured and unstructured data. However, these models require graphs as input, which can be costly to create. To alleviate this downside, we introduce a pipeline that makes use of large language models (LLMs) to automatically generate knowledge graphs from textual data. We then train and evaluate a GNN on the graphs generated by three different LLMs using three different prompting strategies and compare its performance to traditional text-based models. We also evaluate the user- and provider-side fairness of the GNN trained on the different model-prompt combinations and again compare to text-only baselines. Our results show that a GNN trained on automatically generated knowledge graphs strongly outperforms text-only baselines in terms of ranking performance, while showing varying levels of user- and provider-side fairness depending on the configuration.    
\end{abstract}



\maketitle

\input{sections/1._introduction}
\input{sections/2._Related_Work}
\input{sections/3._Methodology}

\input{sections/4._Results}

\input{sections/5._Discussion}


\bibliographystyle{ACM-Reference-Format}
\bibliography{acmart}

\end{document}

%% file: sections/1._introduction.tex
\section{Introduction}
Knowledge graphs (KGs) have proven to be an effective way to combine structured and unstructured data into a single format \cite{yan2018retrospective}. This makes them an interesting concept for recruitment, a field with a considerable amount of both data types. Commonly used data in recruitment, such as educational backgrounds, employment history, skill sets, and industry experience, often have inherent hierarchical and relational structures, laid out in frameworks like the International Standard Classification of Occupations (ISCO) \cite{iloInternationalStandard} and European Skills, Competences, and Occupations (ESCO) \cite{europaOccupations}. While structured data can directly be integrated into knowledge graphs using, for example, manually created ontologies, unstructured textual data, which is present in r\'{e}sum\'{e}s and job descriptions, is more difficult to include. However, being manually created data sources, written specifically with the goal to be as clear and comprehensive as possible, these texts are highly relevant for Job Recommender Systems (JRSs) \cite{al2012survey, de2021job}. Given the availability of raw texts in many domains, recently, there has been an emergence of Automated Knowledge Graph Construction (AKGC), aiming to automate the generation of knowledge graphs from textual content. While this has traditionally been done using deep-learning-based pipelines \cite{zhong2023comprehensive}, recent advances in large language models (LLMs) have turned them into an interesting alternative \cite{carta2023iterative}. This approach is promising for the recruitment domain as well, as it allows for seamless incorporation of CVs and vacancies into knowledge graphs. Beyond integrating heterogeneous data, knowledge graphs enable graph-based recommendation and provide explicit relational structures that facilitate explainability and fairness analysis.


However, the question remains whether LLM-based knowledge graph construction can generate sufficiently rich graphs for job recommendation. Therefore, we aim to answer the following research question: \textit{``To what extent are large language models capable of generating high-quality knowledge graphs from CVs and vacancies?''} This will be done through the following sub-questions:

\begin{description}
    \item[SQ1:] How do large language model-based automated knowledge graph construction approaches differ in terms of their resulting graph quality for recruitment?
    \item[SQ2:] To what extent does the linking of the automatically-generated knowledge graphs to existing taxonomies improve performance?
    \item[SQ3:] To what extent do automatically-generated knowledge graphs affect multi-stakeholder fairness?
\end{description}

To answer these questions, we compared the AKGC performance of three open-source LLMs (Qwen, Gemma, Llama) using three different prompting strategies (structured, semi-structured, unstructured). The AKGC performance of each model/prompt combination was determined by training a graph-based job recommender system on the triples generated by each combination. The normalized discounted cumulative gain (nDCG) was then used to determine the recommender system performance. The resulting triples of each model/prompt combination were additionally linked to the ISCO and ESCO taxonomies to study the potential increase in recommender system performance when using such taxonomies. Finally, we evaluated user- and provider-side fairness, specifically gender and location bias, across all models and baselines.\footnote{This study was pre-registered; see \url{https://osf.io/qpvzm/}}

We find that our pipeline greatly increases graph connectedness, density, and clustering compared to the raw LLM outputs. Whereas the raw LLM outputs failed to deal with token mismatching due to a lack of higher-level relations being included, our inclusion of `bridge' triples and entity resolution largely circumvents these shortcomings. Additionally, we find that including triples linking nodes to existing taxonomies has a mostly negligible impact on the resulting graphs. Nevertheless, we see that a job recommender system trained on LLM-generated graphs substantially outperforms traditional text-only baselines. Lastly, we find that the effects on user- and provider-side fairness vary considerably across configurations, with no consistent improvement over text-only baselines.

%% file: sections/2._Related_Work.tex
\section{Related Work}
Initially, automated knowledge graph construction relied heavily on manual or rule-based methods, which, despite their precision, required extensive human effort and lacked adaptability \cite{zhong2023comprehensive}. Recent advancements in deep learning, mostly using a combination of named entity recognition (NER), entity typing, and linking, have reduced these limitations \cite{zaratiana2024gliner}. Even more recent approaches have incorporated large language models, which have several benefits compared to DL-based models. They are often more flexible, more comprehensively understand the text within CVs/vacancies, and do not require extensive training to perform well \cite{kommineni2024human}. However, they also have drawbacks; most importantly, they require considerably more computing power to run, can hallucinate information, and can ignore (ontology) constraints \cite{zhang2024extract}.

\subsection{Large Language Models for Knowledge Graph Construction}
LLMs' ability to generate both natural and structured language outputs makes them highly relevant for automated knowledge graph generation. While manually extracted triples or rule-based extraction methods may offer superior graph quality, these approaches are prohibitively expensive. LLMs can offer a good balance between flexible and `intelligent' triple extraction and lower costs. As a result, LLMs have been used for knowledge graph construction in a number of fields, such as cybersecurity \cite{huang2024ctikg}, biodiversity \cite{kommineni2024human}, service-oriented computing \cite{yu2023bear}, and healthcare \cite{gao2025large, yang2024llm}. However, to the best of our knowledge, they have yet to be utilized for AKGC in recruitment. 

Depending on the task at hand, LLMs can be given varying degrees of freedom: static schema-based, dynamic schema-based, and schema-free approaches have all been explored for AKGC \cite{bian2025llm}. Static schema-based approaches constrain triple extraction to predefined entity and relation types, emphasizing consistency and precision \cite{kommineni2024towards, lu2026karma}. Schema-free approaches, conversely, circumvent the need for a predefined ontology, allowing the model to determine which entities and relationships are relevant to the source data \cite{carta2023iterative, zhang2024extract}. Dynamic schema-based approaches offer a middle ground, allowing the schema to be
induced, refined, or extended throughout the extraction process \cite{bai2025autoschemakg}.

Besides the level of freedom that the LLM is given, the specific domain also determines what LLMs can be used. For more privacy-intensive and high-risk domains, such as recruitment, the use of proprietary LLMs is prohibited, making open-source models such as Qwen \cite{yang2025qwen3}, Llama \cite{touvron2023llama}, and Gemma \cite{kamath2025gemma} the only alternative. 

\subsubsection{Job Recommender Systems}
\label{sec:JRS_rw}

Job recommender systems focus on the person-job fit (PJF) problem, i.e., given a job posting $j$ and a resume $r$, predict the matching degree between job $j$ and resume $r$. The dominant approach for the last decade, due to the textual nature of both resumes and job postings, treated PJF as a supervised text-matching task over the free-text fields of r\'{e}sum\'{e}s and job postings, where job postings and r\'{e}sum\'{e}s are embedded in a latent space using different representation learning techniques \cite{kaya2023exploration, PJFNN:2018, APJFNN:2018}. To enhance the learned representations and quality of PJF, recruiters' historical matches are used \cite{WANG202214}, or, alternatively, the search-session history is used to enhance candidate representation \cite{SearchHistory2022}.

Text-matching based representation learning techniques typically focus primarily on unstructured textual fields. Graph-based approaches, on the other hand, provide a more natural way to jointly incorporate structured data (such as job categories, required skills, etc.) together with unstructured texts. Furthermore, graph-based approaches provide explicit, interpretable connections between job seekers and vacancies. Besides being suited for heterogeneous data; graph-based approaches also enable the inclusion of hierarchical relations in the data. Through inference and taxonomy linking, graph-based approaches can connect entities that would not be considered similar by text-only models. As a result, there has been considerable previous work on graph-based JRS. 

Previous work on graph-based job recommendation has explored the modelling of candidate–vacancy interactions, professional networks, and different dimensions of person-job fit \cite{yang2022modeling, WHIN:2024, LinkSage:2025}. In previous work, we introduced OKRA, a GNN that explicitly tackles the multi-stakeholder aspect of PJF while also focusing on explainability \cite{schellingerhout2025okra}. OKRA embeds individual candidate–vacancy sub-graphs and assigns them a two-way matching score.

\subsection{Knowledge Graph Construction for Recruitment}
\label{sec:kgcr}
Recruitment texts present unique challenges compared to traditional knowledge graph construction. Job seekers' r\'esum\'es often include implicit phrasing (e.g., ``My position at ABC inc. has given me experience in X and Y''), which can lead to issues for existing AKGC pipelines, which are often trained on more `encyclopedic' texts (e.g., ``The capital of Denmark is Copenhagen'') \cite{zhou2024universalner}. Furthermore, the `subjects' of many statements are not included in the text. For example, when a candidate lists their skills, or a vacancy lists its requirements, it is implied that the candidate and vacancy are the subject of the `has\_skill'/`requires\_skill' relationships, but this is not directly stated. This implicit presentation can be problematic for conventional DL models like GLiNER \cite{zaratiana2024gliner}. As a result, we anticipate LLMs will offer a good solution to this difficult peculiarity. This leads us to formulate the following hypotheses for SQ1: 

\begin{description}
    \item[\textbf{H1a:}] Out of the three tested LLMs, Qwen will perform the best, followed by Llama and Gemma, in accordance with their general performance.\footnote{\url{https://llm-stats.com/leaderboards/llm-leaderboard} rankings as of December 2025.}
    \item[\textbf{H1b:}] Providing models with a structured (static, schema-based) prompt will lead to the best overall performance.
    \item[\textbf{H1c:}] A job recommender system trained on an automatically-generated knowledge graph will outperform text-embedding-based baselines.  
\end{description}

The quality of the graphs will be evaluated twice: once using the triples generated by the models directly, and once after having performed inference over the resulting knowledge graph. We expect Qwen and a structured approach to be superior in both scenarios.

\subsubsection{Taxonomy Linking}
One major advantage in the field of job recommendation is the existence of rich taxonomies that link different skills, qualities, and job functions to one another; specifically, the international standard classification of occupations (ISCO) \cite{international2012international} and the European Skills, Competences, Qualifications and Occupations (ESCO) taxonomies \cite{commision2022european}. These taxonomies aim to alleviate some of the common difficulties that arise in recruitment; specifically, semantic mismatch between CVs and vacancies. While phrases such as `Front-End Developer' and `User Interface Engineer' refer to the exact same function, they have no overlap in actual tokens. Both job titles, however, would be linked to the same taxonomy code, and therefore immediately be linked to all the required and preferred skills for that job as well \cite{saroglou2025enhancing, nikolaev2023intelligent}. Therefore, we formulate the following hypothesis for SQ2:

\begin{description}
    \item[\textbf{H2:}] Linking the data to an existing taxonomy will boost performance significantly, as it will allow more hierarchical relations to be found.
\end{description}

Although taxonomy linking will require additional queries of the LLMs, we expect this increased computational cost to be justified by the increase in performance. 

\subsection{Fairness in job recommendation}
With job recommendation being a multi-stakeholder domain, fairness is often highly complex \cite{abdollahpouri2019multi, kaya2025mapping}. Fairness for one stakeholder can impede fairness for another, and each stakeholder has different sensitive attributes that need to be accounted for \cite{geyik2019fairness, kumar2023fairness}. Candidates, on the one hand, could face discrimination based on personal characteristics such as gender, age, and ethnic background, while companies, on the other hand, could be unfairly treated due to features such as size, location, and industry \cite{kaya2026human, kumar2023fairness, schellingerhout2025okra}. Balancing multiple sorts of fairness for one stakeholder type can already be challenging, but doing so for different stakeholders simultaneously is especially difficult \cite{forster2026skill, hu2025fairwork}. Nevertheless, given its classification as a high-risk domain, fairness in recruitment should always be a primary concern. We therefore aim to evaluate the user- and provider-side bias of our graph-based approach, as well as existing text-only state-of-the-art baselines. We focus specifically on gender bias for candidates and location bias for companies. This leads us to formulate the following hypothesis:

\begin{description}
    \item[\textbf{H3:}] Converting texts into graphs will make them less prone to biased language, leading to a decrease in user- and provider-side bias.\footnote{This is a deviation from our pre-registration, as our data did not allow for hierarchical bias analysis.} 
\end{description}

\subsection{Contributions}
Our work makes multiple contributions to the field. Firstly, we design an end-to-end pipeline for automated knowledge graph construction using LLMs. This pipeline includes three different prompting strategies (structured, semi-structured, unstructured) and multiple steps to ensure and improve graph connectedness and quality. Furthermore, we determine the added value of linking the generated graphs to existing taxonomies (ISCO and ESCO) and performing inference over them. We then evaluate the recommender system performance of all resulting combinations and compare to existing text-only baselines. Lastly, we perform user- and provider-side fairness evaluation of all combinations and baselines. 

%% file: sections/3._Methodology.tex
\section{Methodology}
For our experiments, we had access to a dataset provided by Jobindex.\footnote{\url{https://jobindex.dk}} The dataset included a set of 10{,}584 vacancy texts, 83{,}804 structured CV representations, and 242{,}167 interactions between the two. Our dataset was multilingual, with predominantly Danish text (92.64\%, with 7.36\% being in English). To balance computational costs and statistical power, we restricted our dataset to candidates with at least 15 candidate-vacancy interactions and at least one positive match. This filtering resulted in 24,057 candidate-vacancy pairs (approximately 10\% of the original dataset). Our interaction dataset consisted of manually-labeled matches. Recruiter-identified matches were assigned a relevance grade of 1, regardless of subsequent candidate acceptance or rejection. Candidate–vacancy pairs without a recorded recruiter match were assigned a relevance grade of 0. The final evaluation dataset contained 4{,}167 positive and 19{,}890 negative pairs across 1{,}156 candidates. 

Furthermore, candidates' CVs were not fed into the LLMs due to privacy concerns, but were converted to a knowledge graph using an ontology based on the pre-defined structure of the data.\footnote{The ontology can be found on our GitHub Repository: \url{https://github.com/Roan-Schellingerhout/AKGC_WSDM}.} The resulting triples were treated the same as the vacancy triples during the rest of the pipeline. The interaction data was not used when generating the graphs, instead being used as the ground truth values to label the final candidate-vacancy sub-graphs. A visualization of our pipeline can be found on our \href{https://github.com/Roan-Schellingerhout/AKGC_WSDM}{GitHub repository.}

\subsection{Comparing LLM-based Graph Construction}
\begin{table*}[t]
\begin{tabular}{@{}rrccccc@{}}
\toprule
\textbf{Model} & \textbf{Prompt} & \textbf{Avg. No. of Characters} & \textbf{Avg. No. of Triples} & \textbf{Total No. of Triples} & \textbf{\% Empty Triples} & \textbf{Uniqueness} \\ \midrule
           & Structured      & 1200.94                         & 15.72                        & 166392                        & 0.12                      & 0.886                      \\ 
Qwen       & Semi-structured & 1376.46                         & 17.48                        & 185023                        & 0.01                      & 0.882                      \\ 
           & Unstructured    & 4613.16                         & 49.51                        & 523967                        & 0.00                      & 0.964                      \\ \midrule
           & Structured      & 539.44                          & 7.95                         & 84149                         & 0.00                      & 0.872                      \\ 
Gemma      & Semi-structured & 1264.79                         & 17.18                        & 181806                        & 0.00                      & 0.890                      \\ 
           & Unstructured    & 3684.69                         & 45.02                        & 476478                        & 0.00                      & 0.969                      \\ \midrule
           & Structured      & 1431.83                         & 20.65                        & 218596                        & 0.01                      & 0.860                      \\ 
Llama      & Semi-structured & 1315.40                         & 19.13                        & 202503                        & 0.01                      & 0.821                      \\ 
           & Unstructured    & 2553.10                         & 31.12                        & 329346                        & 0.83                      & 0.976                      \\ \bottomrule
\end{tabular}
\caption{An overview of the raw graphs generated by the different model/prompt combinations. Uniqueness indicates the share of unique triples in the output.}
\label{tab:output_descriptives}
\end{table*}

To address SQ1, we evaluated the performance of several large language model-based methods in constructing knowledge graphs from recruitment data. Specifically, we compared the KG generation performance of Qwen3,\footnote{\url{https://huggingface.co/Qwen/Qwen3-4B-Instruct-2507}} Gemma,\footnote{\url{https://huggingface.co/google/gemma-3n-E4B-it}} and Llama.\footnote{\url{https://huggingface.co/meta-llama/Llama-3.2-3B-Instruct}} Each model was queried for each job listing using three different prompting strategies: structured, semi-structured, and unstructured.\footnote{The system prompt was the same for each model, and can be found on our \href{https://github.com/Roan-Schellingerhout/AKGC_WSDM}{GitHub repository}.} These prompts instructed the model to extract different types of triples that could be relevant for determining a potential match from the vacancy texts. Prompts were engineered iteratively and verified before running the experiment by comparing model outputs to a small sample of manually-annotated vacancies.\footnote{The sample of manually-annotated vacancies, as well as all the model prompts, can be found on our \href{https://github.com/Roan-Schellingerhout/AKGC_WSDM}{GitHub repository}.}


The structured prompt restricted extraction to predefined entity and relation types, while the semi-structured prompt allowed models to extend this schema. The unstructured prompt imposed no schema constraints, providing only general instructions regarding information relevant to job recommendation. 

After setting the system prompt, KGs were generated by feeding each vacancy into the different models. The models were instructed to return lists of triples containing the subject, predicate, and object of each relevant relation. Outputs were limited to a total of 4096 tokens, and the models were instructed to provide at most one hundred triples per vacancy. An overview of the characteristics of the raw outputs of the models can be found in \cref{tab:output_descriptives}. Triples were extracted using a regex pattern designed to accommodate common output-format variations. Outputs that could not be parsed were treated as extraction failures rather than manually corrected, ensuring that the results represent a fully automated pipeline (\cref{tab:output_descriptives}).

Although we initially intended to include non-LLM-based knowledge graph construction approaches as baselines, preliminary experiments using a GLiNER-based \cite{zaratiana2024gliner} knowledge graph construction pipeline yielded few or no meaningful triples, likely due in part to the implicit nature of relationships in recruitment texts (see \cref{sec:kgcr}). Consequently, we excluded this pipeline from our main experiments, as its output was insufficient for a meaningful downstream comparison. 

\subsection{Integration of Structured Data}   
A major strength of knowledge graphs is their ability to incorporate hierarchical relations between nodes, e.g., `franchise manager' being a sub-group of `manager'. Such higher-order triples are not guaranteed to be included in the automatically-generated knowledge graphs. To account for this, we added a taxonomy-linking step in our pipeline. For this, we again used the same three LLMs, this time tasked with determining the most relevant International Standard Classification of Occupations (ISCO) job classifications and European Skills, Competences, Qualifications and Occupations (ESCO) classifications for each candidate/vacancy. Considering the prohibitively large number of possible ISCO and ESCO codes, we first individually selected the 20 most relevant ISCO and ESCO codes for each CV/vacancy triples list. This was done using DaJobBERT \cite{zhang2022kompetencer}, a version of DaBERT\footnote{\url{https://huggingface.co/Maltehb/danish-bert-botxo}} fine-tuned specifically on Danish recruitment data. All lists of triples and all ISCO/ESCO codes (and their definitions) were embedded, and the 20 codes with the highest cosine similarity to each list of triples were selected as potential matches. Then, the LLMs were provided with the lists of triples, as well as the lists of potential ISCO/ESCO codes and their definitions, and tasked to match the ISCO and ESCO codes to the triples. This was done separately, so the model had access to both the top 20 ISCO and top 20 ESCO codes. Linking was again done separately for each of the three LLMs to determine their efficacy in this task.

\subsubsection{Entity resolution}
Each model received the same prompts and input data; regardless, they could differ in their output of subjects, predicates, and objects. To limit the total number of unique entities, we performed entity resolution \cite{obraczka2021embedding}. The goal of this step was to coalesce entities that were given different names by the different models, but essentially captured the same concept. Similarity was determined in two stages: first, through Term Frequency-Inverse Document Frequency (TF-IDF) similarity, and then through semantic similarity based on DaJobBERT embeddings. In both steps, similarity was calculated using hierarchical navigable small world graphs \cite{malkov2018efficient}. For this, we used a similarity threshold of 0.98 as a cut-off point (set using trial-and-error). Out of 662{,}278 unique entities, 22{,}920 clusters including more than one entity were formed. This reduced the total number of entities to 610{,}440 (-7.83\%). We additionally included `similar\_to' edges for entities that had a DaJobBERT similarity of 0.88 or higher. We determined the current clustering behavior to be a reasonable trade-off between the benefit of lowering the total number of entities and the risk of incorrectly clustering entities through chaining. We performed entity resolution twice; once after receiving the LLMs' initial triple outputs, and once after having additionally added bridge and ISCO/ESCO triples.

\subsubsection{Bridge triples}
To further improve the connectedness of the sub-graphs, we additionally included `bridge triples' in the knowledge graphs. Specifically, these triples had the aim of connecting entities to broader concepts (such as linking a job title to an industry) and connecting related entities that were not properly resolved to one another (i.e., the LLMs performed an additional step of entity resolution). These bridge triples were created at the candidate-vacancy pair level; for each candidate-vacancy pair for which we wanted to determine a matching score, we prompted the LLMs to find bridge triples between the candidate- and vacancy-triples. This was done once using all three models, as the prompt for bridging was the same for the structured, semi-structured, and unstructured approaches.\footnote{The bridging prompt can be found in our \href{https://github.com/Roan-Schellingerhout/AKGC_WSDM}{GitHub repository}.} The bridge triples generated by each model were only used in the final knowledge graph generated by that model, i.e., bridge triples generated by one model were not used in the graphs generated by the others, even if they included relevant links.

\subsection{Candidate-vacancy sub-graph creation}
For configurations involving inference, the lists of triples generated by the different models and prompting strategies were first combined into full-sized knowledge graphs. For each model/prompt combination, we combined all of the lists of triples (those for vacancies, CVs, bridges, ISCO codes, and ESCO codes) into a single large knowledge graph (i.e., nine knowledge graphs in total, one for each combination). We then performed inference over the knowledge graphs to increase density and include the aforementioned hierarchical information using the rules defined in a manually-made ontology, as well as those defined in the ISCO and ESCO taxonomies. This ontology defined the relationships between different types of data, such as the ISCO hierarchy (code, unit, minor, sub-major, major), the different levels of education (high school up to doctorate), as well as inverse, transitive, reflexive, etc., properties of the triples. 

To then be able to perform multi-stakeholder recommendation, we split each full-sized knowledge graph into smaller candidate-vacancy sub-graphs \cite{schellingerhout2025okra}. A candidate-vacancy sub-graph consists of a subset of the paths between each candidate-vacancy pair for which we want to determine a ranking score. To find this subset of paths, we utilized a bounded bidirectional breadth-first shortest-path search and set intersections to extract relevant 2-hop and 3-hop paths, after which valid context nodes and an artificial target edge were added.\footnote{Multiple search strategies were tested, including k-random walk and exhaustive breadth first search; we opted for our approach as it struck a balance between speed and the richness of the found graphs.} This artificial target edge was added to ensure connectedness for downstream recommendation. All reported connectedness metrics were calculated before adding this edge. This approach was deemed to provide a good balance between search speed and graph comprehensiveness.

We generated 24{,}057 candidate–vacancy sub-graphs per model/\\prompt combination, labeled according to the corresponding interaction data. As our focus is on graph quality rather than evaluating reciprocal recommendation, we only performed candidate-side recommendation, ranking approximately 20 vacancies per candidate.


\subsubsection{Determining the Value of Inference}
While the aforementioned inference over the knowledge graphs leads to a considerable increase in nodes and edges, the question remains whether this increase actually leads to higher quality graphs. If the signal-to-noise ratio of the added nodes and edges is poor, the increase in density could actually harm the quality of the candidate-vacancy sub-graphs. As a baseline for evaluating the inference-based pipeline, we also used the original candidate–vacancy subgraphs directly, without combining them into a full knowledge graph or performing additional subgraph extraction; i.e., the combination of the CV triples, vacancy triples, bridge triples, and, optionally, the ISCO and ESCO triples for a single candidate-vacancy pair. Combining three LLMs, three prompting strategies, and the inclusion or exclusion of taxonomy linking and inference resulted in 36 experimental configurations.

\subsection{Recommendation performance}
To finally evaluate the recommender system performance using the graphs generated by the different LLMs, we use OKRA, a state-of-the-art multi-stakeholder job recommender system \cite{schellingerhout2025okra}. OKRA was optimized using LambdaRank focusing on maximizing the nDCG score of the model. Therefore, final ranking performance was also evaluated using the nDCG scores of the model using the different LLM-inputs (nDCG@10). To ensure each LLM's generated graphs were being evaluated fairly, we performed hyperparameter tuning on each model separately for each LLM input type. Hyperparameter tuning was performed through a Tree-structured Parzen Estimator for Bayesian optimization \cite{bergstra2011algorithms} using the Optuna \cite{akiba2019optuna} library. Our training set consisted of 80\% of the data, with the validation set and test set both containing 10\%. We performed a grouped split to ensure all interactions of a given candidate were grouped in a single set to prevent data leakage.  

We compare the performance of the graph-based approach to traditional text-based approaches, which overwhelmingly represent the state of the art (see \cref{sec:JRS_rw}). Specifically, we evaluate two configurations of DaJobBERT: one bi-encoder and one cross-encoder model. Additionally, we compare our results to the current model running at Jobindex:
a fine-tuned next-sentence cross-encoder \cite{kaya2026analyzing} based on Sentence-Pair BERT \cite{kaya2023exploration}, which has shown state-of-the-art performance on our dataset. Lastly, we also report the performance of a random ranker, to give an indication of the difficulty of the ranking task on our dataset. 

\begin{table*}[t!]
\centering
\label{tab:metrics_isco_false}
\resizebox{\textwidth}{!}{
\begin{tabular}{ll cccccc cccccc}
\toprule
& & \multicolumn{6}{c}{\textbf{No Inference}} & \multicolumn{6}{c}{\textbf{With Inference}} \\
\cmidrule(lr){3-8} \cmidrule(lr){9-14}
\textbf{Model} & \textbf{Prompt} & \textbf{Valid Paths} & \textbf{Path Len} & \textbf{Nodes} & \textbf{Edges} & \textbf{Density} & \textbf{Clust.} & \textbf{Valid Paths} & \textbf{Path Len} & \textbf{Nodes} & \textbf{Edges} & \textbf{Density} & \textbf{Clust.} \\
\midrule
\multirow{3}{*}{Qwen}  & structured      & 95.61\% & 3.14 & 47.7 & 55.5 & 0.0533 & 0.0417 & 88.07\% & 3.60 & 6.53 & 7.55 & 0.4255 & 0.4330 \\
                       & semi-structured & 98.49\% & 3.14 & 51.1 & 60.9 & 0.0506 & 0.0482 & 89.80\% & 3.58 & 6.39 & 7.28 & 0.4296 & 0.4382 \\
                       & unstructured    & 97.00\% & 3.50 & 86.1 & 130.8 & 0.0423 & 0.0722 & 75.12\% & 4.16 & 6.75 & 7.26 & 0.3810 & 0.3686 \\ \midrule
\multirow{3}{*}{Gemma} & structured      & 95.00\% & 3.13 & 42.4 & 53.9 & 0.0696 & 0.0581 & 90.48\% & 3.55 & 6.72 & 8.00 & 0.4233 & 0.4172 \\
                       & semi-structured & 97.85\% & 3.14 & 51.1 & 69.2 & 0.0604 & 0.0679 & 92.81\% & 3.48 & 6.57 & 7.76 & 0.4296 & 0.4371 \\
                       & unstructured    & 97.81\% & 3.14 & 75.7 & 107.6 & 0.0428 & 0.1063 & 91.95\% & 3.52 & 6.54 & 7.69 & 0.4279 & 0.4418 \\ \midrule
\multirow{3}{*}{Llama} & structured      & 86.78\% & 3.01 & 48.5 & 63.0 & 0.0564 & 0.0605 & 88.74\% & 3.36 & 6.36 & 7.87 & 0.4531 & 0.4850 \\
                       & semi-structured & 83.98\% & 3.06 & 47.0 & 58.0 & 0.0553 & 0.0492 & 89.13\% & 3.31 & 6.48 & 8.22 & 0.4540 & 0.4921 \\
                       & unstructured    & 46.10\% & 3.55 & 55.8 & 70.2 & 0.0497 & 0.0549 & 72.00\% & 3.92 & 6.64 & 7.48 & 0.4041 & 0.3996 \\
\bottomrule
\end{tabular}
}
\caption{Graph Generation Metrics \textbf{without} having performed taxonomy linking. Shows the effect of no inference vs. with inference. Valid paths indicate the share of generated sub-graphs that have a path connecting the CV and vacancy nodes.}
\label{tab:no_isco}
\end{table*}

\subsection{Multi-stakeholder Fairness Evaluation}
To estimate \textbf{user-side bias}, we made use of inferred gender, as European legislation \cite{GDPR2016} has forbidden the storage of such a sensitive attribute. Gender inference was done using a simple gender frequency table based on a set of  $\sim$600K self-reported name-gender pairs. We generated this name-gender frequency table and assigned the label \emph{Male} or \emph{Female} to each job seeker for which the gender was not provided, based on the most frequent label associated with their first name.\footnote{Our analysis was restricted to binary gender categories due to limited data availability.} While this added additional noise to our evaluation, as inferred gender might not always be correct, it allowed us to study the claim that not storing sensitive attributes will also prevent discrimination based on those attributes. Gender bias was then defined as the performance disparity ($\Delta P$) between men and women in terms of nDCG@10 \cite{fu2020fairness}. Performance disparity measures the difference in model performance for candidates falling in the two groups. If the model performs better for one gender, this indicates an unfair bias. In our experiments, we consider women to be the protected group, meaning a positive value of $\Delta P$ indicates a bias in favor of men, a negative value of $\Delta P$ indicates a bias in favor of women, with a $\Delta P$ of 0 being seen as unbiased. 

For \textbf{provider-side fairness}, conversely, we consider \emph{disparate visibility} ($\Delta V$) \cite{gomez2024moregin}. We looked into location bias, specifically between rural and urban areas. Considering our dataset predominantly consists of Danish companies, we define the greater Copenhagen area as \emph{urban} and every other region as \emph{rural}. In our dataset 52.27\% of vacancies stem from the greater Copenhagen area, despite this area making up less than a quarter of the Danish population. This metric determines the difference in exposure a group receives between the full dataset and the list of recommendations. To then calculate the disparate visibility, we find the fraction of \emph{recommended} vacancies from rural areas and compare this to the fraction of such items in the full dataset. A lower value indicates the protected group shows up in the recommendations \emph{less} often than in the full dataset, indicating the model tends to discriminate against those jobs. For our use case, we determine 0 to be the optimal value.

%% file: sections/4._Results.tex
\section{Results}
Our results indicate that our approach outperforms text-only models by a significant margin, regardless of the model/prompt combination being used. However, differences exist between the model/prompt combinations. We now report our results in detail.

\subsection{SQ1: LLM-generated Graph Quality}
\label{sec:quality}
Our results clearly show the efficacy of including bridge triples. The raw graphs generated from the CVs and vacancies are disconnected more often than not, ranging from around 20\% all the way to 80\%+;\footnote{The exact values without bridge triples can be found in our \href{https://github.com/Roan-Schellingerhout/AKGC_WSDM}{GitHub repository}.} including the bridge triples causes the connectedness to exceed 95\% for most model/prompt combinations (\cref{tab:no_isco}).  

\begin{figure}[b]
    \centering
    \begin{minipage}[t]{0.2\textwidth}
        \centering
        \includegraphics[width=\linewidth]{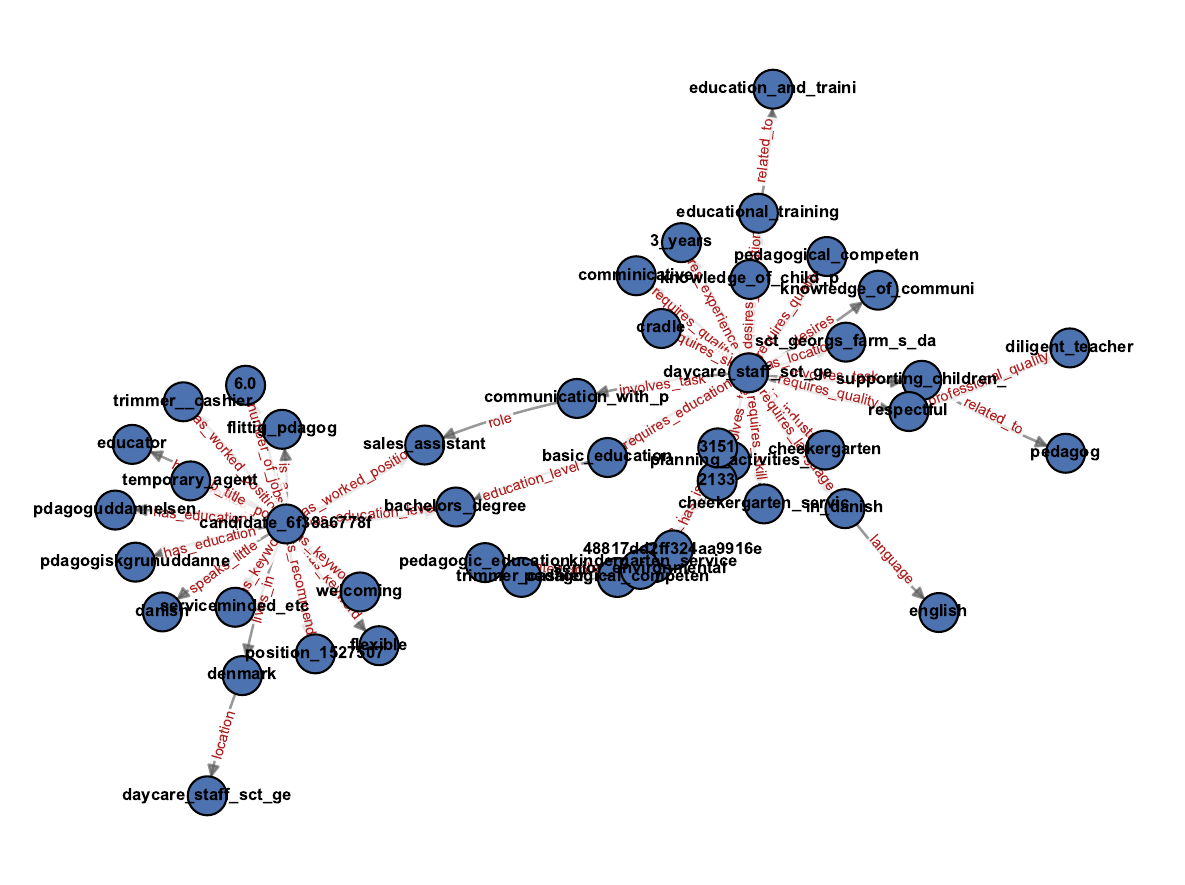}
        \subcaption{Example sub-graph (without inference).}
        \label{fig:no_inference_graph}
    \end{minipage}
    \hfill 
    \begin{minipage}[t]{0.2\textwidth}
        \centering
        \includegraphics[width=\linewidth]{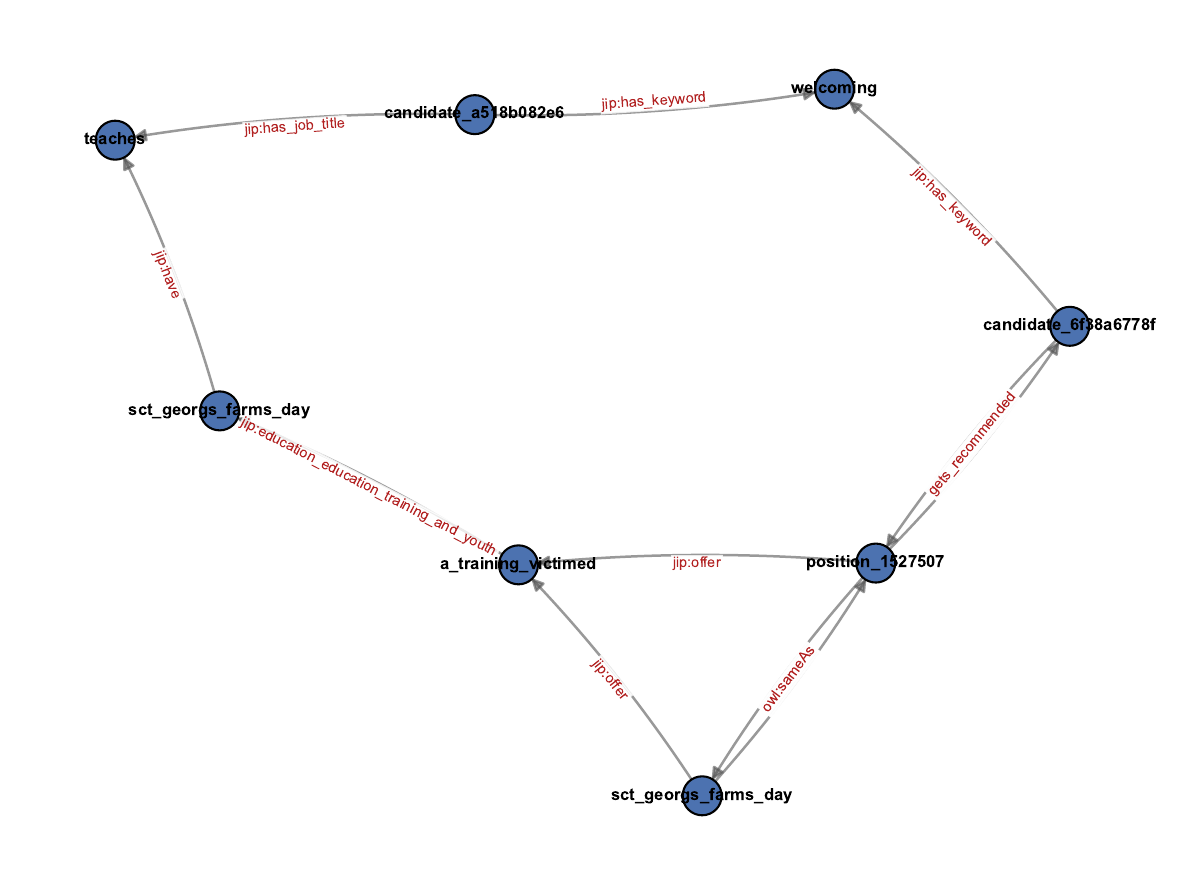}
        \subcaption{The same sub-graph after having performed inference.}
        \label{fig:with_inference_graph}
    \end{minipage}
    \caption{Two example graphs generated by Qwen-structured.}
\end{figure}

We see that for most model/prompt combinations, even without inference, the candidate and vacancy nodes are consistently connected; for Qwen and Gemma, valid paths exist in at least 95\% of candidate–vacancy pairs without inference. Llama exhibits lower connectedness across all three prompting strategies, particularly with the unstructured prompt. We also see that there are large differences in node and edge counts; the unstructured prompts generally lead to substantially larger graphs in terms of nodes and edges compared to the structured and semi-structured prompts. However, as indicated by the density and clustering coefficient metrics, these additional nodes and edges do not necessarily lead to denser subgraphs. As can be seen in \cref{fig:no_inference_graph}, the resulting graph resembles a hub-and-spoke network. 

Alternatively, when performing inference first and then recreating candidate-vacancy sub-graphs later, we see that fewer candidate-vacancy pairs are connected. Although inference only \emph{adds} nodes and edges, this is still a sensible result. Inference adds a considerable number of nodes and edges, making a comprehensive path search prohibitively expensive computationally. Thus, searching for paths between the candidate- and vacancy-node requires a more lightweight approach, which may not always be able to find a path. However, when paths are found, we can see noticeable differences compared to the no-inference results. Paths are approximately 10–20\% longer on average, depending on the model/prompt combination, even though the total number of nodes and edges is less than a third compared to the no-inference scenario. Combined with the higher density and clustering coefficient, this indicates the graphs are denser, including fewer leaf nodes (\cref{fig:with_inference_graph}).

\subsubsection{Recommender System Performance}
All three baselines performed comparably, with the in-house model at Jobindex outperforming the other two by a slight margin (\cref{tab:baselines}). As indicated by the relatively high random baseline performance, the ranking task on our dataset is relatively `easy'. Considering our dataset contains approximately 20 to-be-ranked vacancies per candidate, any random shuffle of the list of vacancies will constitute a relatively `good' ranking. The performance of a graph neural network trained on the automatically-generated knowledge graphs is good across the board (\cref{tab:ranking_performance}). Although differences between model/prompt combinations are present, even the worst-performing combinations outperform text-only methods by a considerable margin. 

\begin{table}[t]
\centering
\begin{tabular}{lc}
\toprule
\textbf{Baseline} & \textbf{nDCG@10} \\
\midrule
Random                  & $\sim$0.30 \\
DaJobBERT bi-encoder    & 0.5193 \\
DaJobBERT next-sentence & 0.4847 \\
Jobindex baseline       & \textbf{0.5419} \\
\bottomrule
\end{tabular}
\caption{Test set performance of the baseline models (nDCG@10). The highest score is highlighted in bold.}
\label{tab:baselines}
\end{table}

\begin{table*}[b]
\centering
\renewcommand{\arraystretch}{0.9}
\setlength{\tabcolsep}{4pt}
\begin{tabular*}{\textwidth}{@{\extracolsep{\fill}}llcccc@{}}
\toprule
& & \multicolumn{2}{c}{\textbf{No Inference}} & \multicolumn{2}{c}{\textbf{With Inference}} \\
\cmidrule(lr){3-4} \cmidrule(l){5-6}
\textbf{Model} & \textbf{Prompt} & \textbf{No Taxonomy} & \textbf{Taxonomy} & \textbf{No Taxonomy} & \textbf{Taxonomy} \\
\midrule
\multirow{3}{*}{Qwen}
& structured   & $0.6947 \pm 0.0305$ & $0.7907 \pm 0.0219$ & $0.7834 \pm 0.0304$ & $0.7853 \pm 0.0302$ \\
& semi-structured  & $0.7533 \pm 0.0207$ & $0.7836 \pm 0.0211$ & $0.7824 \pm 0.0299$ & $\mathbf{0.7937 \pm 0.0264}$ \\
& unstructured & $0.7038 \pm 0.0272$ & $0.7594 \pm 0.0225$ & $0.7466 \pm 0.0372$ & $0.7444 \pm 0.0339$ \\
\midrule
\multirow{3}{*}{Gemma}
& structured   & $0.7688 \pm 0.0205$ & $0.8065 \pm 0.0197$ & $0.8053 \pm 0.0276$ & $0.7878 \pm 0.0281$ \\
& semi-structured  & $0.7711 \pm 0.0213$ & $0.7753 \pm 0.0232$ & $0.8130 \pm 0.0215$ & $\mathbf{0.8156 \pm 0.0217}$ \\
& unstructured & $0.7669 \pm 0.0218$ & $0.7471 \pm 0.0260$ & $0.8132 \pm 0.0249$ & $0.6341 \pm 0.0342$ \\
\midrule
\multirow{3}{*}{Llama}
& structured   & $0.7595 \pm 0.0212$ & $0.8049 \pm 0.0199$ & $0.7985 \pm 0.0243$ & $\underline{\mathbf{0.8237 \pm 0.0251}}$ \\
& semi-structured  & $0.7902 \pm 0.0209$ & $0.6953 \pm 0.0295$ & $0.7874 \pm 0.0254$ & $0.8216 \pm 0.0244$ \\
& unstructured & $0.7734 \pm 0.0215$ & $0.6274 \pm 0.0329$ & $0.7566 \pm 0.0360$ & $0.7555 \pm 0.0363$ \\
\bottomrule
\end{tabular*}
\caption{Test set performance (nDCG@10 $\pm$ standard error) of the different model/prompt combinations, split across no inference/with inference and no taxonomy linking/with taxonomy linking. The highest score per model is highlighted in bold and the best score overall is \underline{underlined}.}
\label{tab:ranking_performance}
\end{table*}

Overall, we observe that each model is sensitive to the specific combination of factors it is exposed to. Generally, however, structured and semi-structured prompts perform best, with unstructured prompts only occasionally achieving comparable performance. Despite the varying performance across configurations, our results indicate that performing inference over the raw graphs generated by the LLMs generally improves ranking performance. Without taxonomy linking, performing inference leads to improved performance across all model/prompt combinations except for Llama with semi-structured and unstructured prompts. When taxonomy linking is applied, however, the impact of inference varies across models: it has a limited impact on Qwen, a mixed impact depending on the prompt type for Gemma, and a consistently positive impact on Llama across all three prompt types.

\subsection{SQ2: Integrating Taxonomies}
\label{sec:int_tax}
Surprisingly, linking the generated graphs to the ISCO and ESCO taxonomies had little effect on their structural characteristics. Without inference, connectedness increased by at most 0.16 percentage points across configurations, whereas with inference, improvements ranged from 0.15 to 2.89 percentage points. Although taxonomy linking generally increased node and edge counts, particularly for Gemma and Llama, its impact on density and clustering was limited. This suggests that many of the added nodes are leaf nodes connected exclusively to either the CV or vacancy. The full graph generation metrics with taxonomy linking are available in our \href{https://github.com/Roan-Schellingerhout/AKGC_WSDM}{GitHub repository}.

\subsection{SQ3: Fairness Evaluation}

\begin{table}[b]
\centering
\begin{tabular}{lcc}
\toprule
\textbf{Baseline}       & \textbf{$\Delta P$} & \textbf{$\Delta V$} \\
\midrule
DaJobBERT bi-encoder    & 0.0876             & 0.0222              \\
DaJobBERT next-sentence & 0.0561             & 0.0141              \\
Jobindex baseline       & \textbf{0.0358}             & \textbf{-0.0127}             \\
\bottomrule
\end{tabular}
\caption{Test set fairness of the baseline models. Candidate-side performance disparity (gender bias) is denoted as $\Delta P$ and Company-side disparate visibility (location bias) is denoted as $\Delta V$. The best scores are highlighted in bold.}
\label{tab:fairness_baselines}
\end{table}

\begin{table*}[t]
\centering
\renewcommand{\arraystretch}{0.85}
\setlength{\tabcolsep}{3pt}
\label{tab:metrics_bias}
\begin{tabular*}{\textwidth}{@{\extracolsep{\fill}}llcccccccc@{}}
\toprule
& & \multicolumn{4}{c}{\textbf{No Inference}} 
  & \multicolumn{4}{c}{\textbf{With Inference}} \\
\cmidrule(lr){3-6} \cmidrule(l){7-10}
& & \multicolumn{2}{c}{\textbf{No Taxonomy}} 
  & \multicolumn{2}{c}{\textbf{Taxonomy}} 
  & \multicolumn{2}{c}{\textbf{No Taxonomy}} 
  & \multicolumn{2}{c}{\textbf{Taxonomy}} \\
\cmidrule(lr){3-4} \cmidrule(lr){5-6} 
\cmidrule(lr){7-8} \cmidrule(l){9-10}
\textbf{Model} & \textbf{Prompt} 
& $\Delta P$ & $\Delta V$ 
& $\Delta P$ & $\Delta V$ 
& $\Delta P$ & $\Delta V$ 
& $\Delta P$ & $\Delta V$ \\
\midrule
\multirow{3}{*}{Qwen}
& structured      & -0.0720 &  0.0168 & -0.0584 & 0.0195 &  0.1350 & 0.0270 &  0.1526 & 0.0133 \\
& semi-structured & -0.0311 &  0.0303 & -0.0205 & 0.0249 &  0.0164 & 0.0140 &  0.0510 & 0.0439 \\
& unstructured    & -0.0448 &  0.0141 & \textbf{-0.0129} & 0.0141 & -0.0716 & \textbf{-0.0048} & -0.1285 & 0.0055 \\
\midrule
\multirow{3}{*}{Gemma}
& structured      & -0.0830 &  0.0222 & -0.0322 & -0.0075 &  0.1187 & 0.0225 &  0.0737 & 0.0147 \\
& semi-structured & -0.0508 &  0.0303 & \underline{\textbf{0.0054}} & 0.0384 & -0.0135 & 0.0295 & -0.0449 & \underline{\textbf{-0.0004}} \\
& unstructured    &  0.0370 & -0.0157 & -0.0194 & 0.0357 &  0.0932 & 0.0152 & -0.0123 & -0.0022 \\
\midrule
\multirow{3}{*}{Llama}
& structured      & -0.0351 & 0.0276 &  0.0158 & 0.0573 & \textbf{0.0127} & 0.0292 & -0.0193 & 0.0117 \\
& semi-structured & -0.0253 & 0.0195 & -0.0487 & 0.0087 &  0.0558 & 0.0267 &  0.0478 & 0.0281 \\
& unstructured    & -0.0949 & 0.0276 &  0.0322 & \textbf{0.0033} & 0.0657 & 0.0079 & -0.0137 & 0.0062 \\
\bottomrule
\end{tabular*}
\caption{Test set fairness evaluations of the different model/prompt 
combinations. Candidate-side performance disparity (gender bias) is 
denoted as $\Delta P$ and company-side disparate visibility (location 
bias) is denoted as $\Delta V$. The best score per model is highlighted 
in bold and the best scores overall are \underline{underlined}.}
\label{tab:fairness_eval}
\end{table*}

Looking at user-side fairness, all three text-only baselines discriminate against female job seekers (\cref{tab:fairness_baselines}). Especially DaJobBERT with a bi-encoder architecture performs considerably better for men than for women. The next-sentence model and the Jobindex baseline show a similar but smaller gender bias. For provider-side fairness, we see that both DaJobBERT-based models positively discriminate towards rural vacancies, including them in their top-10 recommendation lists more often than they appear in the dataset. In contrast, Jobindex's baseline is biased towards urban vacancies, slightly overrepresenting them in its recommendations by 1.27\%.

For the graph-based approaches, we see multiple trends for user-side bias (\cref{tab:fairness_eval}). Firstly, when inference is not performed, almost all model/prompt combinations positively discriminate towards women. Without taxonomy linking, all combinations, with the exception of Gemma-unstructured, perform better for women than for men. Including ISCO- and ESCO-triples moves the $\Delta P$-values closer to 0 for most combinations, indicating a decrease in bias. Performing inference has widely varied impacts on user-side fairness. Specifically for Qwen-structured and Gemma-structured, performing inference causes a large increase in bias, both with and without taxonomy linking. For Llama, however, this same prompting strategy does not cause considerable bias. On the provider-side, conversely, our results for graph-based approaches are more consistent (\cref{tab:fairness_eval}). We see that most model/prompt combinations, regardless of inference and taxonomy linking, show a slight bias in favor of rural vacancies. Generally, though, both positive- and negative location bias is very limited, with the highest $\Delta V$ being shown by Llama-structured without inference and with taxonomy linking, which has a 5.73\% bias in favor of rural vacancies.

%% file: sections/5._Discussion.tex
\section{Discussion and Conclusion}
We now discuss our results to evaluate our hypotheses and answer our research questions. 

\subsection{SQ1: LLM Graph Quality}
We first assess how large language model-based automated knowledge graph construction approaches differ in terms of their resulting graph quality for recruitment (RQ1).

\subsubsection{Graph Connectedness}
Our results from \cref{sec:quality} highlight a trade-off between directly using LLM-generated sub-graphs and performing inference over a combined knowledge graph. While the former generally results in higher connectedness, the latter produces substantially denser and more clustered sub-graphs. The decrease in connectedness can be attributed to the computational limitations of rediscovering paths in the combined knowledge graph rather than to inference itself.



\subsubsection{Recommendation Performance}
Regardless, we see that performing inference generally improves recommendation performance, although the magnitude and direction of this effect vary across model/prompt combinations. Although this step requires extra resources initially -- the definition of inference rules, actually performing inference on a multi-million-edge knowledge graph, and recreating the candidate-vacancy sub-graphs -- this additional cost generally leads to improved downstream recommendation performance. Additionally, the resulting graphs are substantially smaller, leading to less compute being required for model training.

Overall, our results show that Llama achieves the highest individual performance, whereas Gemma performs best on average, with Qwen performing the worst on average. For all models, the structured and semi-structured prompts generally lead to the highest performance, with the unstructured prompt performing noticeably worse on average. While the semi-structured prompt leads to the highest average performance for Qwen and Gemma, the structured prompt performs best for Llama. Surprisingly, we see that even poorly-connected configurations (e.g., Llama-unstructured) can reach relatively high performance, suggesting that a high degree of connectedness is not necessarily a prerequisite for good recommendation performance. Therefore, our results do not support hypothesis H1a (\textit{``...Qwen will perform the best...''}), while providing some support for H1b (\textit{``...a structured prompt will lead to the best overall performance''}). However, given the small difference in average performance between the structured and semi-structured prompts, we cannot conclusively establish the superiority of either prompt type. However, all graph-based approaches greatly outperformed traditional text-only models, leading us to accept H1c (\textit{``A job recommender system trained on an automatically-generated knowledge graph will outperform text-embedding-based baselines''}).

\subsection{SQ2: Taxonomy Linking}
Surprisingly, linking the graphs generated by the LLMs to existing recruitment taxonomies does not substantially improve the density or connectedness of the graphs, either with or without inference. This suggests that the added nodes are often leaf nodes, despite the primary goal of including taxonomies being to form more `high-order' links between nodes. One possible explanation is that LLMs did not properly connect nodes to their high-level concepts, rather than a shortcoming of taxonomies in general. Interestingly, the effect of taxonomy linking on recommendation performance varies considerably across model/prompt combinations. While some weaker-performing configurations benefit from the additional taxonomy information, others experience a decrease in ranking performance. For example, taxonomy linking improves Qwen-structured without inference from an nDCG@10 of 0.6947 to 0.7907, whereas Gemma-unstructured with inference decreases from 0.8132 to 0.6341. Although taxonomy linking improves performance for the majority of configurations, it leads to a slight decrease in average recommendation performance. One possible explanation is that taxonomy linking compensates for missing relationships in less informative graphs, while introducing redundant or incorrectly linked information into already informative graphs. Overall, our results do not support H2 (\textit{``Linking ... will boost performance...''}).

\subsection{SQ3: User- and Provider-side Fairness}
Generally, both the baselines and the graph-based approaches showed relatively small user- and provider-side bias, with some exceptions. Nevertheless, all three text-only baselines exhibited a bias against female job seekers, while Jobindex's baseline additionally showed a small bias against rural vacancies. Our graph-based approaches showed more varied trends: without inference, most model/prompt combinations favored both groups under consideration (women and rural vacancies). Configurations incorporating inference exhibited increased disparities against these groups in several cases, although this trend was not universal. Specifically, for Llama-structured with taxonomy linking, the best-performing configuration in our experiments, inference caused the model's gender bias to switch from slightly favoring men to slightly favoring women. Simultaneously, provider-side location bias decreased, bringing recommendation exposure closer to parity. Since the effects on fairness vary across configurations, and improvements are not consistently observed, our results do not support H3 (\textit{``Converting texts into graphs ... will decrease ... bias.''}).

\subsection{Limitations and Future Work}
Due to limited access to computing resources, our experiments were done using smaller versions of the LLMs: the 4-billion-parameter versions of Qwen and Gemma, and the 3-billion-parameter version of Llama. While this is, to an extent, a strength of our findings -- even low-parameter versions of these LLMs are capable of generating graphs that enable strong ranking performance -- they may also have been the cause for the rejection of H2 (\textit{``Linking ... will boost performance significantly...''}). It could be the case that these simpler models insufficiently grasp the meaning of each taxonomy code, leading them to include incorrect or redundant links. Therefore, future work could study the potential performance gains of using increasingly large LLMs for triple generation and taxonomy linking. 

Furthermore, although configurations incorporating inference generally achieve higher ranking performance, the improvements are not universal and cannot be attributed exclusively to the inferred relationships. Since inference is performed over a combined knowledge graph, the resulting candidate–vacancy sub-graphs are obtained through a separate extraction step, potentially affecting the information available to the recommender. Isolating these effects would require an additional control in which sub-graphs are extracted from the knowledge graph without performing inference.

Additionally, although our results indicate that bridge triples substantially improve graph connectedness, we did not independently evaluate their contribution to downstream recommendation performance. Given that the graphs' connectedness is considerably lower without bridge triples, we hypothesize that their removal would worsen recommendation performance. However, graph connectedness does not necessarily translate into ranking effectiveness. Evaluating this hypothesis would require reconstructing the knowledge graphs without bridge triples and repeating the subsequent processing and recommendation experiments. Given the computational cost of this additional evaluation, we leave the isolation of their downstream contribution to future work.

A further limitation concerns the evaluation of knowledge graph quality. Although we assess structural characteristics such as connectedness, density, and clustering, as well as downstream recommendation performance, these metrics do not directly establish the semantic correctness of the generated triples. A more comprehensive evaluation would require independent manual annotation of a sample of the generated triples. Such a sample should be stratified across models, prompting strategies, and triple types, including extracted, inferred, and bridge triples, as well as taxonomy links. Domain experts could then evaluate whether the generated relationships are in line with the source data and semantically meaningful. 

Another consideration is the validation of fairness in job recommendation. Although our quantitative fairness metrics allow for direct comparisons between configurations, they operationalize specific notions of fairness that may not fully reflect the perspectives of the stakeholders involved. For example, different stakeholders can have different expectations regarding equitable recommendations, and improvements in fairness for one stakeholder can come at the expense of another \cite{kaya2025mapping}. Consequently, our conclusions on fairness are limited both by the protected attributes considered and by the specific fairness notions operationalized through our metrics.

Lastly, our pipeline contains multiple steps which are computationally costly and cannot be parallelized. Whereas triple extraction only has to be done once per vacancy/CV and therewith constitutes an initial computational overhead, bridge triples are generated for each unique candidate-vacancy pair, and therefore need to be created for every to-be-ranked combination. Furthermore, considering our finding that performing inference leads to the highest performance, graph inference and sub-graph generation need to be performed as well. Although this is quick for a single candidate-vacancy pair, it still introduces additional computing cost when processing a large number of potential matches. As a result, our approach should be used exclusively as a reranker to prevent excessive computing cost and environmental impact.

\section*{Acknowledgments}
This work was supported by the Danish Data Science Academy (Visit Grant 2025) and the Faculty of Science and Engineering at Maastricht University (2024 FSE Starter Grant).

%% file: acmart.bib
@article{zhong2023comprehensive,
  title={A comprehensive survey on automatic knowledge graph construction},
  author={Zhong, Lingfeng and Wu, Jia and Li, Qian and Peng, Hao and Wu, Xindong},
  journal={ACM Computing Surveys},
  volume={56},
  number={4},
  pages={1--62},
  year={2023},
  publisher={ACM New York, NY}
}

@article{yan2018retrospective,
  title={A retrospective of knowledge graphs},
  author={Yan, Jihong and Wang, Chengyu and Cheng, Wenliang and Gao, Ming and Zhou, Aoying},
  journal={Frontiers of Computer Science},
  volume={12},
  pages={55--74},
  year={2018},
  publisher={Springer}
}

@inproceedings{zhang2024extract,
  title={Extract, Define, Canonicalize: An LLM-based Framework for Knowledge Graph Construction},
  author={Zhang, Bowen and Soh, Harold},
  booktitle={Proceedings of the 2024 Conference on Empirical Methods in Natural Language Processing},
  pages={9820--9836},
  year={2024}
}

@article{kommineni2024human,
  title={From human experts to machines: An LLM supported approach to ontology and knowledge graph construction},
  author={Kommineni, Vamsi Krishna and K{\"o}nig-Ries, Birgitta and Samuel, Sheeba},
  journal={arXiv preprint arXiv:2403.08345},
  year={2024}
}

@article{carta2023iterative,
  title={Iterative zero-shot llm prompting for knowledge graph construction},
  author={Carta, Salvatore and Giuliani, Alessandro and Piano, Leonardo and Podda, Alessandro Sebastian and Pompianu, Livio and Tiddia, Sandro Gabriele},
  journal={arXiv preprint arXiv:2307.01128},
  year={2023}
}

@inproceedings{zhou2024universalner,
  title={UniversalNER: Targeted Distillation from Large Language Models for Open Named Entity Recognition},
  author={Zhou, Wenxuan and Zhang, Sheng and Gu, Yu and Chen, Muhao and Poon, Hoifung},
  year={2024},
  booktitle={The Twelfth International Conference on Learning Representations}
}

@inproceedings{zaratiana2024gliner,
  title={GLiNER: Generalist Model for Named Entity Recognition using Bidirectional Transformer},
  author={Zaratiana, Urchade and Tomeh, Nadi and Holat, Pierre and Charnois, Thierry},
  booktitle={Proceedings of the 2024 Conference of the North American Chapter of the Association for Computational Linguistics: Human Language Technologies (Volume 1: Long Papers)},
  pages={5364--5376},
  year={2024}
}

@misc{iloInternationalStandard,
	author = {{International Labor Organization}},
	title = {{I}nternational {S}tandard {C}lassification of {O}ccupations ({I}{S}{C}{O})},
	howpublished = {\url{https://ilostat.ilo.org/methods/concepts-and-definitions/classification-occupation/}},
	year = {2008},
	note = {[Accessed 20-03-2025]},
}

@misc{europaOccupations,
	author = {{European Commission}},
	title = {{O}ccupations},
	howpublished = {\url{https://esco.ec.europa.eu/en/classification/occupation_main}},
	year = {},
	note = {[Accessed 20-03-2025]},
}

@inproceedings{gomez2024moregin,
  title={MOReGIn: Multi-Objective Recommendation at the Global and Individual Levels},
  author={G{\'o}mez, Elizabeth and Contreras, David and Boratto, Ludovico and Salam{\'o}, Maria},
  booktitle={European Conference on Information Retrieval},
  pages={21--38},
  year={2024},
  organization={Springer}
}

@inproceedings{fu2020fairness,
  title={Fairness-aware explainable recommendation over knowledge graphs},
  author={Fu, Zuohui and Xian, Yikun and Gao, Ruoyuan and Zhao, Jieyu and Huang, Qiaoying and Ge, Yingqiang and Xu, Shuyuan and Geng, Shijie and Shah, Chirag and Zhang, Yongfeng and others},
  booktitle={Proceedings of the 43rd international ACM SIGIR conference on research and development in information retrieval},
  pages={69--78},
  year={2020}
}

@InProceedings{schellingerhout2025okra,
author="Schellingerhout, Roan
and Barile, Francesco
and Tintarev, Nava",
title="OKRA: An Explainable, Heterogeneous, Multi-stakeholder Job Recommender System",
booktitle="Advances in Information Retrieval",
year="2025",
publisher="Springer Nature Switzerland",
address="Cham",
pages="343--359",
isbn="978-3-031-88711-6"
}

@article{malkov2018efficient,
  title={Efficient and robust approximate nearest neighbor search using hierarchical navigable small world graphs},
  author={Malkov, Yu A and Yashunin, Dmitry A},
  journal={IEEE transactions on pattern analysis and machine intelligence},
  volume={42},
  number={4},
  pages={824--836},
  year={2018},
  publisher={IEEE}
}

@article{bergstra2011algorithms,
  title={Algorithms for hyper-parameter optimization},
  author={Bergstra, James and Bardenet, R{\'e}mi and Bengio, Yoshua and K{\'e}gl, Bal{\'a}zs},
  journal={Advances in neural information processing systems},
  volume={24},
  year={2011}
}

@inproceedings{akiba2019optuna,
  title={Optuna: A next-generation hyperparameter optimization framework},
  author={Akiba, Takuya and Sano, Shotaro and Yanase, Toshihiko and Ohta, Takeru and Koyama, Masanori},
  booktitle={Proceedings of the 25th ACM SIGKDD international conference on knowledge discovery \& data mining},
  pages={2623--2631},
  year={2019}
}

@article{gao2025large,
  title={Large language model powered knowledge graph construction for mental health exploration},
  author={Gao, Shan and Yu, Kaixian and Yang, Yue and Yu, Sheng and Shi, Chenglong and Wang, Xueqin and Tang, Niansheng and Zhu, Hongtu},
  journal={Nature Communications},
  volume={16},
  number={1},
  pages={7526},
  year={2025},
  publisher={Nature Publishing Group UK London}
}

@inproceedings{yang2024llm,
  title={An LLM supported approach to ontology and knowledge graph construction},
  author={Yang, Hang and Xiao, Liang and Zhu, Rujun and Liu, Ziji and Chen, Jianxia},
  booktitle={2024 IEEE International Conference on Bioinformatics and Biomedicine (BIBM)},
  pages={5240--5246},
  year={2024},
  organization={IEEE}
}

@article{bian2025llm,
  title={LLM-empowered knowledge graph construction: A survey},
  author={Bian, Haonan},
  journal={arXiv preprint arXiv:2510.20345},
  year={2025}
}

@inproceedings{kommineni2024towards,
  title={Towards the Automation of Knowledge Graph Construction using Large Language Models.},
  author={Kommineni, Vamsi Krishna and K{\"o}nig-Ries, Birgitta and Samuel, Sheeba},
  booktitle={NLP4KGC@ SEMANTiCS},
  pages={19--34},
  year={2024}
}

@article{lu2026karma,
  title={Karma: Leveraging multi-agent llms for automated knowledge graph enrichment},
  author={Lu, Yuxing and Wu, Wei and Zhao, Xukai and Peng, Rui and Wang, Jinzhuo},
  journal={Advances in Neural Information Processing Systems},
  volume={38},
  pages={56421--56453},
  year={2026}
}

@article{bai2025autoschemakg,
  title={Autoschemakg: Autonomous knowledge graph construction through dynamic schema induction from web-scale corpora},
  author={Bai, Jiaxin and Fan, Wei and Hu, Qi and Zong, Qing and Li, Chunyang and Tsang, Hong Ting and Luo, Hongyu and Yim, Yauwai and Huang, Haoyu and Zhou, Xiao and others},
  journal={arXiv preprint arXiv:2505.23628},
  year={2025}
}

@inproceedings{huang2024ctikg,
  title={Ctikg: Llm-powered knowledge graph construction from cyber threat intelligence},
  author={Huang, Liangyi and Xiao, Xusheng},
  booktitle={First Conference on Language Modeling},
  year={2024}
}

@inproceedings{yu2023bear,
  title={Bear: Revolutionizing service domain knowledge graph construction with llm},
  author={Yu, Shuang and Huang, Tao and Liu, Mingyi and Wang, Zhongjie},
  booktitle={International Conference on Service-Oriented Computing},
  pages={339--346},
  year={2023},
  organization={Springer}
}

@article{yang2025qwen3,
  title={Qwen3 technical report},
  author={Yang, An and Li, Anfeng and Yang, Baosong and Zhang, Beichen and Hui, Binyuan and Zheng, Bo and Yu, Bowen and Gao, Chang and Huang, Chengen and Lv, Chenxu and others},
  journal={arXiv preprint arXiv:2505.09388},
  year={2025}
}

@article{touvron2023llama,
  title={Llama: Open and efficient foundation language models},
  author={Touvron, Hugo and Lavril, Thibaut and Izacard, Gautier and Martinet, Xavier and Lachaux, Marie-Anne and Lacroix, Timoth{\'e}e and Rozi{\`e}re, Baptiste and Goyal, Naman and Hambro, Eric and Azhar, Faisal and others},
  journal={arXiv preprint arXiv:2302.13971},
  year={2023}
}

@article{kamath2025gemma,
  title={Gemma 3 technical report},
  author={Kamath, Aishwarya and Ferret, Johan and Pathak, Shreya and Vieillard, Nino and Merhej, Ramona and Perrin, Sarah and Matejovicova, Tatiana and Ram{\'e}, Alexandre and Rivi{\`e}re, Morgane and Rouillard, Louis and others},
  journal={arXiv preprint arXiv:2503.19786},
  volume={4},
  year={2025},
  publisher={ArXiv}
}

@article{saroglou2025enhancing,
  title={Enhancing Job Matching: Occupation, Skill and Qualification Linking with the ESCO and EQF taxonomies},
  author={Saroglou, Stylianos and Diamantaras, Konstantinos and Preta, Francesco and Delianidi, Marina and Benisis, Apostolos and Meyer, Christian Johannes},
  journal={arXiv preprint arXiv:2512.03195},
  year={2025}
}

@article{nikolaev2023intelligent,
  title={An intelligent method for generating a list of job profile requirements based on neural network language models using ESCO taxonomy and online job corpus},
  author = {Nikolaev, Ivan E},
  journal = {Business Informatics},
  volume={17},
  number={2 (eng)},
  pages={71--84},
  year={2023}
}

@misc{commision2022european,
  title={European Skills, Competences, Qualifications, and Occupations},
  author={{European Commission}},
  year={2022}
}

@misc{international2012international,
  title={International Standard Classification of Occupations 2008 (ISCO-08): Structure, Group Definitions and Correspondence Tables},
  author={{International Labour Office}},
  year={2012},
  publisher={International Labour Office Geneva}
}

@inproceedings{zhang2022kompetencer,
  title={Kompetencer: Fine-grained skill classification in danish job postings via distant supervision and transfer learning},
  author={Zhang, Mike and Jensen, Kristian N{\o}rgaard and Plank, Barbara},
  booktitle={Proceedings of the Thirteenth Language Resources and Evaluation Conference},
  pages={436--447},
  year={2022}
}

@article{abdollahpouri2019multi,
  title={Multi-stakeholder recommendation and its connection to multi-sided fairness},
  author={Abdollahpouri, Himan and Burke, Robin},
  journal={arXiv preprint arXiv:1907.13158},
  year={2019}
}

@inproceedings{kaya2025mapping,
  title={Mapping Stakeholder Needs to Multi-Sided Fairness in Candidate Recommendation for Algorithmic Hiring},
  author={Kaya, Mesut and Bogers, Toine},
  booktitle={Proceedings of the Nineteenth ACM Conference on Recommender Systems},
  pages={257--267},
  year={2025}
}

@inproceedings{geyik2019fairness,
  title={Fairness-aware ranking in search \& recommendation systems with application to linkedin talent search},
  author={Geyik, Sahin Cem and Ambler, Stuart and Kenthapadi, Krishnaram},
  booktitle={Proceedings of the 25th acm sigkdd international conference on knowledge discovery \& data mining},
  pages={2221--2231},
  year={2019}
}

@inproceedings{kaya2026human,
  title={Human, Algorithm, or Both? Gender Bias in Human-Augmented Recruiting},
  author={Kaya, Mesut and Bogers, Toine},
  booktitle={The 2026 ACM Conference on Fairness, Accountability, and Transparency},
  pages={5309--5326},
  year={2026}
}

@article{forster2026skill,
  title={From Skill Extraction to Multistakeholder Recommendation: A Two-Stage Framework for Bias Governance in Skills-Based Job Matching},
  author={Forster, Andrea and Autischer, Gregor and Kowald, Dominik and Kopeinik, Simone},
  journal={arXiv preprint arXiv:2607.15707},
  year={2026}
}

@article{kumar2023fairness,
  title={Fairness of recommender systems in the recruitment domain: an analysis from technical and legal perspectives},
  author={Kumar, Deepak and Grosz, Tessa and Rekabsaz, Navid and Greif, Elisabeth and Schedl, Markus},
  journal={Frontiers in big Data},
  volume={6},
  pages={1245198},
  year={2023},
  publisher={Frontiers Media SA}
}

@inproceedings{hu2025fairwork,
  title={FairWork: A Generic Framework For Evaluating Fairness In LLM-Based Job Recommender System},
  author={Hu, Yuhan and Lyu, Ziyu and Bai, Lu and Cui, Lixin},
  booktitle={Proceedings of the 48th International ACM SIGIR Conference on Research and Development in Information Retrieval},
  pages={3964--3968},
  year={2025}
}

@misc{GDPR2016,
  title = {General Data Protection Regulation (EU) 2016/679},
  author = {European Parliament and Council},
  year = {2016},
  url = {https://eur-lex.europa.eu/legal-content/EN/TXT/?uri=CELEX%3A32016R0679},
  note = {Accessed: 2026-07-23}
}

@article{al2012survey,
  title={A survey of job recommender systems},
  author={Al-Otaibi, Shaha T and Ykhlef, Mourad and others},
  journal={International Journal of the Physical Sciences},
  volume={7},
  number={29},
  pages={5127--5142},
  year={2012}
}

@article{de2021job,
  title={Job recommender systems: A review},
  author={De Ruijt, Corn{\'e} and Bhulai, Sandjai},
  journal={arXiv preprint arXiv:2111.13576},
  year={2021}
}

@inproceedings{obraczka2021embedding,
  title={Embedding-assisted entity resolution for knowledge graphs},
  author={Obraczka, Daniel and Schuchart, Jonathan and Rahm, Erhard},
  booktitle={Second International Workshop on Knowledge Graph Construction},
  year={2021}
}

@inproceedings{kaya2023exploration,
  title={An exploration of sentence-pair classification for algorithmic recruiting},
  author={Kaya, Mesut and Bogers, Toine},
  booktitle={Proceedings of the 17th ACM Conference on Recommender Systems},
  pages={1175--1179},
  year={2023}
}

@article{kaya2026analyzing,
  title={Analyzing the Effects of a Human-in-the-Loop Candidate Recommendation Algorithm at Jobindex},
  author={Kaya, Mesut and Bogers, Toine},
  journal={ACM Transactions on Recommender Systems},
  year={2026},
  publisher={ACM New York, NY}
}

@article{PJFNN:2018,
author = {Zhu, Chen and Zhu, Hengshu and Xiong, Hui and Ma, Chao and Xie, Fang and Ding, Pengliang and Li, Pan},
title = {Person-Job Fit: Adapting the Right Talent for the Right Job with Joint Representation Learning},
year = {2018},
issue_date = {September 2018},
publisher = {Association for Computing Machinery},
address = {New York, NY, USA},
volume = {9},
number = {3},
issn = {2158-656X},
doi = {10.1145/3234465},
journal = {ACM Trans. Manage. Inf. Syst.},
month = sep,
articleno = {12},
numpages = {17}
}

@inproceedings{APJFNN:2018,
author = {Qin, Chuan and Zhu, Hengshu and Xu, Tong and Zhu, Chen and Jiang, Liang and Chen, Enhong and Xiong, Hui},
title = {Enhancing Person-Job Fit for Talent Recruitment: An Ability-aware Neural Network Approach},
year = {2018},
isbn = {9781450356572},
publisher = {Association for Computing Machinery},
address = {New York, NY, USA},
doi = {10.1145/3209978.3210025},
booktitle = {The 41st International ACM SIGIR Conference on Research \& Development in Information Retrieval},
pages = {25–34},
numpages = {10},
location = {Ann Arbor, MI, USA},
series = {SIGIR '18}
}

@article{WANG202214,
title = {Person-job fit estimation from candidate profile and related recruitment history with co-attention neural networks},
journal = {Neurocomputing},
volume = {501},
pages = {14-24},
year = {2022},
issn = {0925-2312},
doi = {10.1016/j.neucom.2022.06.012},
url = {https://www.sciencedirect.com/science/article/pii/S0925231222007299},
author = {Ziyang Wang and Wei Wei and Chenwei Xu and Jun Xu and Xian-Ling Mao},
}

@InProceedings{SearchHistory2022,
author= {Hou, Yupeng and Pan, Xingyu and Zhao, Wayne Xin and Bian, Shuqing and Song, Yang and Zhang, Tao and Wen, Ji-Rong},
editor="Bhattacharya, Arnab
and Lee Mong Li, Janice
and Agrawal, Divyakant
and Reddy, P. Krishna
and Mohania, Mukesh
and Mondal, Anirban
and Goyal, Vikram
and Uday Kiran, Rage",
title="Leveraging Search History for Improving Person-Job Fit",
booktitle="Database Systems for Advanced Applications",
year="2022",
publisher="Springer International Publishing",
address="Cham",
pages="38--54",
isbn="978-3-031-00123-9"
}

@inproceedings{yang2022modeling,
  title={Modeling two-way selection preference for person-job fit},
  author={Yang, Chen and Hou, Yupeng and Song, Yang and Zhang, Tao and Wen, Ji-Rong and Zhao, Wayne Xin},
  booktitle={Proceedings of the 16th ACM Conference on Recommender Systems},
  pages={102--112},
  year={2022}
}

@inproceedings{WHIN:2024,
author = {Chen, Hao and Du, Lun and Lu, Yuxuan and Fu, Qiang and Chen, Xu and Han, Shi and Kang, Yanbin and Lu, Guangming and Li, Zi},
title = {Professional Network Matters: Connections Empower Person-Job Fit},
year = {2024},
isbn = {9798400703713},
publisher = {Association for Computing Machinery},
address = {New York, NY, USA},
doi = {10.1145/3616855.3635852},
booktitle = {Proceedings of the 17th ACM International Conference on Web Search and Data Mining},
pages = {96–105},
numpages = {10},
location = {Merida, Mexico},
series = {WSDM '24}
}

@inproceedings{LinkSage:2025,
author = {Liu, Ping and Wei, Haichao and Hou, Xiaochen and Shen, Jianqiang and He, Shihai and Shen, Qianqi and Chen, Zhujun and Borisyuk, Fedor and Hewlett, Daniel and Wu, Liang and Veeraraghavan, Srikant and Tsun, Alex and Jiang, Chengming and Zhang, Wenjing},
title = {LinkSAGE: Optimizing Job Matching Using Graph Neural Networks},
year = {2025},
isbn = {9798400712456},
publisher = {Association for Computing Machinery},
address = {New York, NY, USA},
doi = {10.1145/3690624.3709396},
booktitle = {Proceedings of the 31st ACM SIGKDD Conference on Knowledge Discovery and Data Mining V.1},
pages = {2448–2457},
numpages = {10},
location = {Toronto ON, Canada},
series = {KDD '25}
}
